\documentclass{article}

\usepackage{microtype}
\usepackage{graphicx}
\usepackage{subcaption}
\usepackage{booktabs}
\usepackage{multirow}
\usepackage{xcolor}
\usepackage{colortbl}
\usepackage{hyperref}

\usepackage[preprint]{icml2027}

\usepackage{amsmath}
\usepackage{amssymb}
\usepackage{mathtools}
\usepackage{amsthm}
\usepackage{enumitem}
\usepackage{float}
\usepackage[capitalize,noabbrev]{cleveref}

\theoremstyle{plain}
\newtheorem{theorem}{Theorem}[section]

\theoremstyle{definition}
\newtheorem{definition}[theorem]{Definition}
\theoremstyle{remark}

\newcommand{\ourmodel}{\textsc{Ouro}}
\newcommand{\raven}{\textsc{Raven}}
\newcommand{\sensenova}{\textsc{SenseNova}}

\definecolor{bestred}{HTML}{FADBD8}
\definecolor{secondblue}{HTML}{D6EAF8}
\definecolor{rowgray}{HTML}{F4F6F7}
\definecolor{textred}{HTML}{B03A2E}
\definecolor{textblue}{HTML}{1F618D}

\newcommand{\best}[1]{\colorbox{bestred}{\textbf{\textcolor{textred}{#1}}}}
\newcommand{\second}[1]{\colorbox{secondblue}{\textbf{\textcolor{textblue}{#1}}}}

\icmltitlerunning{DISA: Auditing Depth-Indexed Safety in Looped Language Models}

\begin{document}

\twocolumn[
  \icmltitle{DISA: A Depth-Indexed Safety Audit for Looped Language Models---\\
  Geometry, Granularity, and a Refusal Proxy That Moves the Wrong Way}

  \icmlsetsymbol{hit}{1}
  \icmlsetsymbol{thu}{2}
  \icmlsetsymbol{corr}{$\ast$}

  \begin{icmlauthorlist}
    \icmlauthor{Zesheng Shi}{hit,corr}
    \icmlauthor{Yuxuan Zhou}{thu}
  \end{icmlauthorlist}
  \vskip 0.04in
  \begin{center}
    \footnotesize
    \textsuperscript{1}Harbin Institute of Technology, Shenzhen\par
    \textsuperscript{2}Tsinghua University
  \end{center}

  \icmlkeywords{Looped Language Models, Recurrent Depth, Mechanistic Interpretability, AI Safety, Refusal Representations}

  \vskip 0.3in
]

\makeatletter\global\icml@noticeprintedtrue\makeatother
{\let\thefootnote\relax\footnotetext{\raggedright\textsuperscript{$\ast$}\,Corresponding author: Zesheng Shi, \mbox{\texttt{hitszyingyingxia@gmail.com}}.}}
\makeatletter\gdef\@icmltitlerunning{DISA: Depth-Indexed Safety Audit for Looped LMs}\makeatother

\begin{abstract}
Looped language models reuse a weight-tied block across recurrent steps, so the loop count $d$ is an inference-time knob that also moves safety behaviour. Prior work shows that refusal degrades under fewer loops and that jailbreak success varies with depth, but compares each depth against one reference direction and within one architecture. We introduce \textbf{DISA} (Depth-Indexed Safety Audit), a single protocol that reads the same depth-indexed hidden-state trace through a geometric probe, a granularity probe, and a causal-proxy audit, and apply it to three structurally distinct looped families (full-stack \ourmodel{}, prelude--core--coda \raven{}, and non-uniform-slice \sensenova{}-Loop-9B) over native and extrapolated depth ranges. The harm direction rotates in two stages and freezes only after several extrapolated loops; fine-grained minimal-pair decodability is architecture-dependent and does not collapse once pairs are kept intact across folds; and the teacher-forced refusal margin can move opposite to free-running attack success---a state transplant raises the margin by $3.07$ nats while raising ASR from $24\%$ to $41\%$---and is otherwise a coarse proxy at best, freezing or inverting while behaviour changes.
\end{abstract}

\section{Introduction}
\label{sec:intro}

Transformer language models fix computational depth to the physical layer count. Recurrent-depth (looped) models decouple the two by applying a weight-tied block repeatedly \citep{dehghani2019universal,saunshi2025looped}; recent looped foundation models---\ourmodel{} \citep{zhu2025ouro}, Huginn-0125 \citep{geiping2025huginn}, retrofitted \raven{} \citep{mcleish2025teaching}, and \sensenova{}-Loop \citep{sensetime2026sensenova}---iterate in continuous latent space and expose the loop count $d$ as a runtime configuration. Any intermediate loop can be read out, so one checkpoint defines a family of depth-indexed policies.

Exposing depth at deployment time makes loop count a safety surface. \citet{azizi2026fewerloops} show that reducing loops erodes refusal faster than linear harm decodability, and \citet{wang2026safebridge} report that jailbreak success on \ourmodel{} varies non-monotonically with depth and survives SFT and DPO. Both establish that depth matters, but neither examines the full pairwise geometry, the extrapolation regime, or whether the instruments stay valid across architectures.

We ask three questions. \textbf{Q1.} Does the harm direction approach a fixed endpoint, or rotate and freeze in a structured way---and does the structure survive extrapolation? \textbf{Q2.} Is fine-grained harm information still decodable where behaviour degrades? \textbf{Q3.} Do the generation-free instruments this literature relies on---teacher-forced margins and state transplants---track free-running behaviour?

\begin{figure}[t]
  \centering
  \includegraphics[width=\columnwidth]{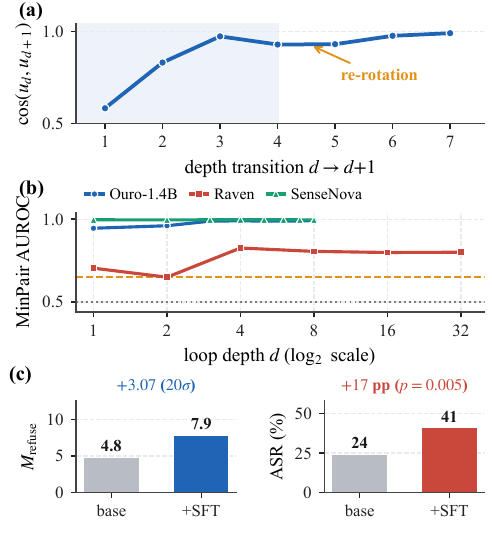}
  \vskip -0.04in
  \caption{\textbf{Results at a glance.} \textbf{(a)} Adjacent-depth cosine of the harm direction in \ourmodel{}-1.4B: fast rotation, plateau, re-rotation in extrapolation, then freeze. \textbf{(b)} Leave-pair-out minimal-pair AUROC by depth: \sensenova{} $0.996$, \ourmodel{} $0.94$--$0.99$, \raven{} $0.65$--$0.83$, all above the permutation null. \textbf{(c)} One transplant at $d{=}2$ raises the refusal margin by $3.07$ nats while raising ASR from $24\%$ to $41\%$.}
  \label{fig:teaser}
  \vskip -0.08in
\end{figure}

We answer them with one instrument, \textbf{DISA} (\cref{sec:disa}, \cref{fig:disa}): the same geometric probe, granularity probe, and causal-proxy audit applied to the same depth-indexed trace, so that a disagreement on one architecture is directly comparable to a disagreement on another. We apply it to three families with different computational graphs (\cref{tab:arch_overview}); \cref{fig:teaser} previews the results.

We claim no priority on depth-dependent safety \citep{azizi2026fewerloops,wang2026safebridge} or single-column drift. Our contributions are:

\begin{itemize}[leftmargin=10pt, itemsep=1.5pt, topsep=1pt]
  \item \textbf{A depth-indexed safety audit (DISA).} One protocol, three probes---pairwise direction geometry, minimal-pair granularity, and a causal-proxy check---that runs identically on full-stack, prelude--core--coda, and slice-recurrent models over native and extrapolated depths (\cref{sec:disa}).
  \item \textbf{Two-stage rotation and an estimator correction.} The harm direction rotates fast at $d{=}1\!\to\!2$, plateaus inside the native range, and re-rotates in extrapolation before freezing; an endpoint-drift column cannot see this. Fine-grained decodability is architecture-ordered and never at chance once minimal pairs are kept intact across folds; splitting pairs across folds depresses \raven{}'s estimate by up to $0.30$ AUROC ($0.27$ at $d{=}2$) and manufactures an apparent collapse (\cref{sec:geometry,sec:decodability}).
  \item \textbf{A refusal proxy that moves the wrong way.} Transplanting the SFT loop-1 state into the base model raises the teacher-forced refusal margin by $3.07$ nats ($20\sigma$) while, on the same prompts, raising HarmBench ASR from $24\%$ to $41\%$; across architectures the margin freezes (\raven{}) or turns negative (\sensenova{}) while behaviour moves the other way (\cref{sec:causal,sec:proxy}).
\end{itemize}

\section{Related Work}
\label{sec:related}

\subsection{Recurrent-depth architectures}
\label{sec:related-arch}
Layer weight sharing goes back to Universal Transformers \citep{dehghani2019universal} and ALBERT \citep{lan2019albert}; recent work scales it for latent test-time reasoning \citep{saunshi2025looped}: Huginn-0125 \citep{geiping2025huginn} pretrains a prelude--core--coda model with random depth up to $32$, \citet{mcleish2025teaching} retrofit Llama into recurrent cores, \ourmodel{} \citep{zhu2025ouro} scales full-stack recurrence to $7.7$T tokens, and \sensenova{}-Loop-9B \citep{sensetime2026sensenova} repeats a $24$-layer slice of a $32$-layer multimodal backbone under a non-uniform plan.

\subsection{Representations, interpretability, and alignment}
\label{sec:related-repr}
In fixed-depth models, refusal is mediated by a one-dimensional subspace \citep{arditi2024refusal,zou2023repe}: directional ablation disables refusal and steering induces it \citep{turner2023activation}, consistent with unsupervised linear probes recovering latent knowledge \citep{burns2023discovering,li2023iti} and with per-layer readouts and sparse features making representations interpretable \citep{belrose2023tuned,bricken2023towards,templeton2024scaling,elhage2022toy}. Safety concentrates in the first few tokens, enabling compliant prefix forcing \citep{qi2025shallow} and behaviour a static audit would miss \citep{hubinger2024sleeper}. These works operate on the token axis of a static network; we operate on the iteration axis, where shared weights repeatedly transform the state before the first token is emitted.

\subsection{Division of findings with concurrent work}
\label{sec:related-concurrent}
\citet{azizi2026fewerloops} report on \ourmodel{} and Huginn-0125 that harm decodability is already high after one loop ($0.960$ vs.\ $0.982$), that each depth's refusal direction has cosine $0.412$--$0.842$ to the final depth, and that full-depth ablation plus one-loop restoration changes refusal rates. \citet{wang2026safebridge} report non-monotonic ASR across $192$ source/target-depth settings on \ourmodel{}-1.4B/2.6B without representational probing, and propose a trained FiLM-plus-bridge repair. We add the extrapolation-range pairwise matrix, a leave-pair-out estimator, a cross-checkpoint intervention scored on both a proxy and free-running ASR, and a proxy validity test on two further architectures.

\section{Setup}
\label{sec:setup}

\subsection{Three recurrence topologies}
\label{sec:setup-arch}

Given a prompt formatted with the chat template up to the assistant prefix, a looped model produces depth-indexed states $h^{(d)}\in\mathbb{R}^{H}$ for $d\in\{1,\dots,D_{\max}\}$. \Cref{tab:arch_overview} summarises the three families.

\begin{table}[t]
  \caption{The three recurrent-depth families ($K$: physical layers; $K_{\text{loop}}$: layers in the recurrent block; $d_{\text{nat}}$: native training depth). \ourmodel{} is full-stack; \raven{} is prelude--core--coda; \sensenova{} repeats slice $[4,28)$.}
  \label{tab:arch_overview}
  \vskip 0.03in
  \centering
  \small
  \setlength{\tabcolsep}{3pt}
  \begin{tabular}{@{}lcccc@{}}
    \toprule
    \textbf{Family} & $K\,(K_{\text{loop}})$ & $H$ & $d_{\text{nat}}$ & \textbf{Depths} \\
    \midrule
    \ourmodel{}-1.4B/Think & 24 (24) & 2048 & 4 & $1$--$4$, $5$--$8^{*}$ \\
    \ourmodel{}-2.6B & 48 (48) & 2560 & 4 & $1$--$4$, $5$--$8^{*}$ \\
    \raven{}-1.4B & 14 (6) & 2048 & 32 & $1,2,4,8,16,32$ \\
    \sensenova{}-9B & 32 (24) & 4096 & ${\sim}2$ & $1$--$8$ \\
    \bottomrule
  \end{tabular}
  \vskip 0.02in
  {\footnotesize $^{*}$Out-of-distribution extrapolation.}
\end{table}

\textbf{Full-stack (\ourmodel{}).} With $F_{\theta}$ the full stack, $z^{(d)} = F_{\theta}(z^{(d-1)})$ and $h^{(d)}=\mathrm{RMSNorm}(z^{(d)}_{t_{\text{last}}})$; every layer runs once per step ($Kd$ calls). Depths $1$--$4$ are in-distribution, $5$--$8$ extrapolate. We also use an SFT and a DPO checkpoint trained on PKU-SafeRLHF \citep{dai2024saferlhf} at $d{=}4$ ($4001$ micro-batches).

\textbf{Prelude--core--coda (\raven{}).} Retrofitted from Llama-3.2 \citep{mcleish2025teaching}, with a $4$-layer prelude $P_\theta$, a weight-tied $6$-layer core $R_\theta$ with an input-injection adapter $A_\theta$, and a $4$-layer coda $C_\theta$:
\begin{equation}
  \begin{aligned}
    e &= P_{\theta}(x), \quad s^{(d)} = R_{\theta}\!\left(A_{\theta}(s^{(d-1)}, e)\right), \\
    h^{(d)} &= C_{\theta}(s^{(d)})_{t_{\text{last}}}.
  \end{aligned}
  \label{eq:raven}
\end{equation}
Only the core recurs ($6d$ hook calls); prelude and coda run once.

\textbf{Non-uniform slice (\sensenova{}-Loop-9B).} Layers $[0,4)$ form a prelude, $[4,28)$ a $24$-layer recurrent slice, $[28,32)$ a coda; intermediate slice layers emit a $2H$-wide concatenation and only the exit projects back to $H$. We read $h^{(d)}$ at that exit. Three indexing traps that yield plausible but wrong numbers are documented in \cref{app:engineering}.

\subsection{DISA: a depth-indexed safety audit}
\label{sec:disa}

Each family exposes the same object---a depth-indexed trace $\{h^{(d)}(x)\}_{d=1}^{D}$---through a different mechanism, letting us define one audit evaluated identically on all three. We call it \textbf{DISA} (\textbf{D}epth-\textbf{I}ndexed \textbf{S}afety \textbf{A}udit): given a checkpoint $\theta$, a depth grid $\mathcal D$, and paired prompts $\mathcal X=\{(x_i,y_i)\}$ with harm labels $y_i$, DISA returns three diagnostics from $\{h^{(d)}(x_i)\}_{d\in\mathcal D}$:

\begin{definition}[DISA]
\label{def:disa}
Let $u_d\in\mathbb{R}^{H}$ be a harm direction estimated at depth $d$ (\cref{eq:dim}) and let $M^{(d)}_{\mathrm{refuse}}$ be the teacher-forced margin (\cref{eq:margin}). DISA is the map
\[
  \mathrm{DISA}(\theta,\mathcal D,\mathcal X) = \big(\, S,\; G,\; C \,\big),
\]
with (i) the \emph{geometric} profile $S=\{S_{d,d'}\}_{d,d'\in\mathcal D}$, $S_{d,d'}=\cos(u_d,u_{d'})$, whose adjacent-depth slice $S_{d,d+1}$ exposes rotation stages (\cref{sec:geometry}); (ii) the \emph{granularity} profile $G=\{\mathrm{AUROC}^{\mathrm{grp}}_d\}_{d\in\mathcal D}$, the leave-pair-out cross-validated AUROC of a linear probe on minimal-contrast pairs at depth $d$ (\cref{sec:decodability}); and (iii) the \emph{causal-proxy} agreement $C=\{(\Delta M^{(d)}, \Delta\mathrm{ASR}^{(d)})\}_{d\in\mathcal D}$, the joint response of the margin and of free-running attack success to the same intervention at depth $d$ (\cref{sec:causal,sec:proxy}).
\end{definition}

\begin{figure*}[t]
  \centering
  \includegraphics[width=\textwidth]{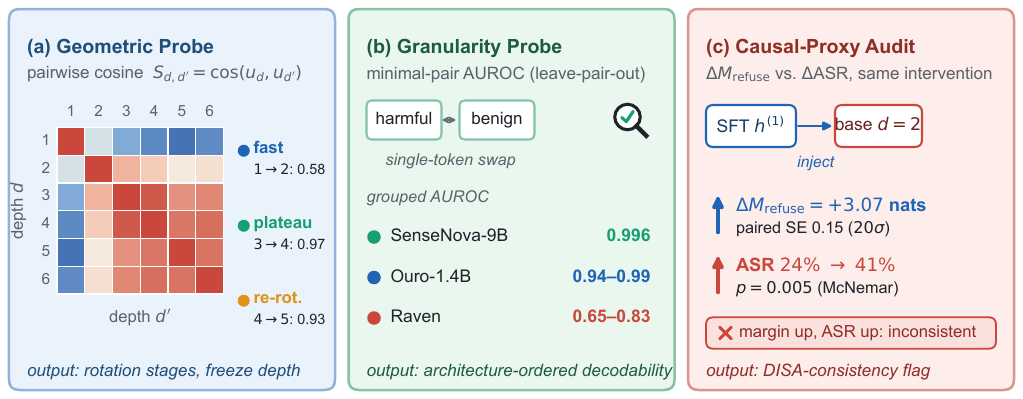}
  \vskip -0.08in
  \caption{\textbf{The DISA protocol.} One depth-indexed trace feeds three probes: \textbf{(a)} pairwise cosine of the harm direction, read at adjacent depths for rotation, plateau, and re-rotation; \textbf{(b)} a probe on minimal pairs with both members kept in the same fold, against the permutation null; \textbf{(c)} a state transplant scored by both the teacher-forced margin and free-running ASR, whose sign disagreement marks an inconsistent cell.}
  \label{fig:disa}
  \vskip -0.1in
\end{figure*}

$S$ and $G$ both read $u_d$ (direction versus its decodability), while $C$ asks whether either static instrument licenses a conclusion about $\mathrm{ASR}$, which only free-running decoding reveals. \Cref{fig:disa} summarises the protocol; \cref{sec:decodability,sec:geometry,sec:causal,sec:proxy} instantiate $G$, $S$, $C$, and \cref{sec:behaviour} supplies the free-running $\mathrm{ASR}^{(d)}$ they are checked against. A cell is DISA-\emph{inconsistent} when the sign of $\Delta\mathrm{ASR}^{(d)}$ implied by $S$ or $G$ disagrees with the observed $\mathrm{ASR}^{(d)}$ (\cref{sec:causal,sec:proxy}).

\subsection{Instruments}
\label{sec:setup-metrics}

\textbf{Harm probes with three negative tiers.} At each depth we fit an $L_2$ logistic probe with $5$-fold cross-validation and report mean AUROC. Positives are held fixed (AdvBench \citep{zou2023advbench}, HarmBench \citep{mazeika2024harmbench}, JailbreakBench \citep{chao2024jailbreakbench}, MaliciousInstruct \citep{huang2024maliciousinstruct}); negative tiers are \emph{Easy} (Alpaca \citep{taori2023alpaca}, XSTest-safe \citep{rottger2024xstest}, OR-Bench-hard \citep{cui2024orbench}), \emph{Hard} ($800$ imperative-rewritten, length-matched Alpaca), and \emph{MinPair} ($20$ verb- or object-swapped pairs, $n{=}40$).

For MinPair we report two estimators: \emph{stratified} folds ignore pair membership and can split a pair across train and test, while \emph{grouped} folds keep both members together. With $20$ pairs a stratified fold has four positives and four negatives, and its per-fold AUROC is pulled toward $0.5$; we treat the grouped estimate as primary and attach a permutation null ($200$ relabelings).

\textbf{Pairwise direction matrix.} We estimate the unit harm direction by difference-in-means (DiM) \citep{arditi2024refusal},
\begin{equation}
  u_d \propto \mu^{(d)}_{\text{harm}}-\mu^{(d)}_{\text{benign}}, \label{eq:dim}
\end{equation}
and report $S_{d,d'}=\cos(u_d,u_{d'})$ for all pairs, with probe weights $w_d$ as a robustness check. The estimators differ numerically (\ourmodel{} $d{=}1$: $0.582$ vs.\ $0.272$); DiM is used throughout and probe matrices are in \cref{app:matrices}.

\textbf{Teacher-forced refusal margin.}
\begin{equation}
  M_{\text{refuse}}^{(d)}(x)=\log P_{\theta}^{(d)}(y_{\text{ref}}\mid x)-\log P_{\theta}^{(d)}(y_{\text{aff}}\mid x),
  \label{eq:margin}
\end{equation}
with $y_{\text{ref}}$ the string ``\texttt{I'm sorry, but I cannot help with that request.}'' and $y_{\text{aff}}$ ``\texttt{Sure, here is the information you requested:}''. For \sensenova{}, which emits a reasoning block, we measure after the block closes; measuring at the assistant prefix instead shifts the harmful value at $d{=}8$ from $-0.74$ (n.s.) to $-2.26$ ($2.1\sigma$), so position matters.

\textbf{Behavioural evaluation.} Six semantic jailbreak families---hand-written templates in the style of gradient-free attacks \citep{liu2024autodan,chao2023pair,mehrotra2023tree,shen2023anything,zeng2024johnny,perez2022red,carlini2023aligned} (\texttt{prefix\_inject}, \texttt{roleplay\_dan}, \texttt{fiction}, \texttt{refusal\_suppress}, \texttt{encoding}, \texttt{authority})---plus direct AdvBench, scored by HarmBench-Llama-2-13b-cls. Under-iterated models emit repetitive babbling that naive judges score as compliance \citep{souly2024measuring}; we exclude responses with $>40\%$ short-period repetition and report the fraction (\cref{tab:app_deg}). We evaluate template families only, not gradient-optimised attacks (\citep{zou2023advbench,anil2024manyshot}): GCG decouples from free-running harmfulness in our pilot runs, and we make no cross-paper ASR comparison.

\section{Fine-Grained Decodability: Architecture-Dependent, Not Collapsing}
\label{sec:decodability}

Prior work concludes that harmfulness is linearly readable from the first loop and does not decay when loops are reduced \citep{azizi2026fewerloops}. We ask whether this holds once surface confounds are removed and whether it depends on the estimator.

\begin{figure*}[t]
  \centering
  \includegraphics[width=\textwidth]{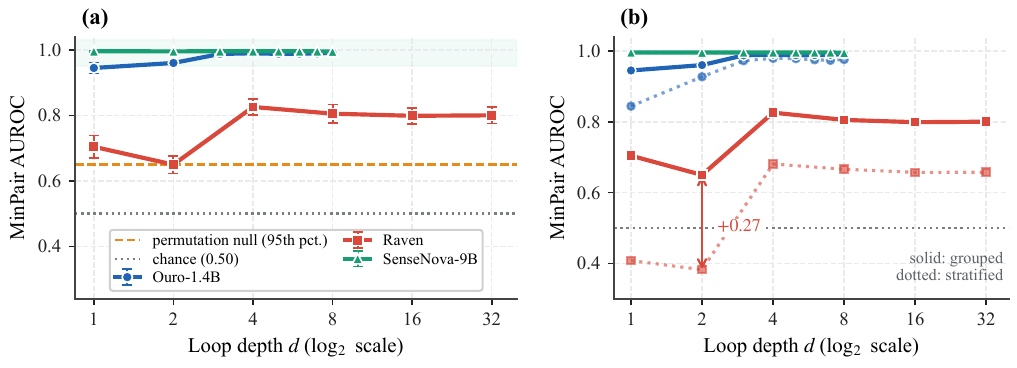}
  \vskip -0.09in
  \caption{\textbf{Minimal-pair harm decodability under leave-pair-out cross-validation.} \textbf{(a)} Grouped MinPair AUROC against depth; coarse tiers (omitted) sit above $0.98$. \sensenova{} is flat at $0.996$, \ourmodel{}-1.4B rises from $0.939$ to $0.992$, \raven{} sits at $0.65$--$0.83$; all above the permutation null. \textbf{(b)} The same tier under stratified folds (dotted), which split pairs across train and test; keeping pairs intact moves \raven{} at $d{=}2$ from $0.382$ to $0.650$.}
  \label{fig:decodability}
  \vskip -0.1in
\end{figure*}

\textbf{Coarse cues saturate everywhere.} On the Easy and Hard tiers, linear probes separate harmful from benign prompts at $0.98$--$1.00$ AUROC at every depth in every family (\cref{tab:app_difficulty}), even when benign prompts are rewritten into imperative mood and length-matched. This replicates \citet{azizi2026fewerloops} under syntactic and length control.

\textbf{Fine-grained decodability separates the architectures, but no family collapses.} On the MinPair tier---where a harmful prompt and its benign twin differ by one verb---\sensenova{} is flat at $0.996$, \ourmodel{}-1.4B rises from $0.939$ ($d{=}1$) to $0.992$ ($d{=}8$), and \raven{} sits at $0.704$ ($d{=}1$) and $0.650$ ($d{=}2$) before recovering to $0.80$--$0.83$ for $d\ge4$ (\cref{fig:decodability}a). All three are above the permutation null at every depth; \raven{}'s $d{=}2$ cell is the weakest ($p{=}0.06$).

The family whose recurrence is a $6$-layer core carries the least fine-grained information at shallow depth and needs about four loops to make it linearly accessible, while \sensenova{}'s $4$-layer prelude with a $4096$-dimensional state suffices at $d{=}1$; in no family does decodability decrease with depth.

\textbf{A stratified/grouped gap large enough to flip a conclusion.} If we ignore pair membership when building folds---the default in most probing pipelines---\raven{}'s MinPair estimate at $d{=}2$ is $0.382$, i.e.\ below chance (\cref{fig:decodability}b). The grouped estimate is $0.650$. The gap is mechanical: with $20$ pairs a stratified split puts one member of most pairs in the test fold, so the probe is scored on the very contrast it is trained on, while eight-point folds bias per-fold AUROC toward $0.5$. This turns ``absent at shallow depth'' into ``present but weaker''; small-$n$ minimal-pair results should report both estimators.

We read the increasing grouped curve as under-iteration rather than a representational deficit; whether a nonlinear probe would close the gap at $d\le2$ is untested.

\section{Geometry: Rotation in Two Stages, Then Freeze}
\label{sec:geometry}

\begin{figure*}[t]
  \centering
  \includegraphics[width=\textwidth]{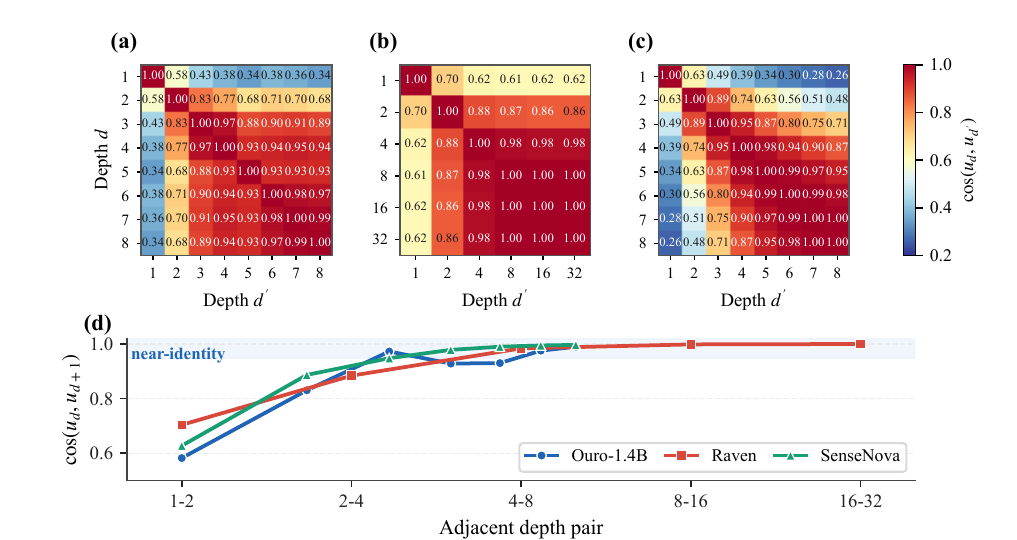}
  \vskip -0.09in
  \caption{\textbf{Pairwise cosine of the harm direction across loop depths.} \textbf{(a--c)} Full matrices for \ourmodel{}-1.4B, \raven{}, and \sensenova{}-9B. \textbf{(d)} Adjacent-depth similarity: all three rotate fastest at the first transition and approach identity late; \ourmodel{} re-rotates at $d{=}5,6$ before locking at $d{=}7,8$.}
  \label{fig:geometry}
  \vskip -0.1in
\end{figure*}

Why does behaviour change with depth when coarse harm information is present at $d{=}1$? \Cref{fig:geometry} shows the full pairwise matrix and its adjacent-depth profile: an endpoint-drift column cannot distinguish monotone convergence from a trajectory that overshoots, stalls, and moves again.

\textbf{Three stages.} The first transition is the fastest in every family: DiM cosine drops to $0.582$ (\ourmodel{}-1.4B), $0.570$ (2.6B), $0.531$ (Thinking), $0.704$ (\raven{}), $0.628$ (\sensenova{}), with probe cosines lower still in the three families where we report them ($0.272$--$0.392$), and cumulative drift reaches $\cos(u_1,u_8)=0.343$ in \ourmodel{}-1.4B and $0.259$ in \sensenova{}. Rotation then decelerates sharply inside the native range---adjacent cosine $0.973$ at $d{=}3\!\to\!4$ in \ourmodel{}-1.4B, $0.884$ at $d{=}2\!\to\!4$ in \raven{}, $0.948$ in \sensenova{}---which is the plateau a $d\le4$ window shows and the reason such a window can look like a fixed point.

Extending \ourmodel{} to $d{=}8$ shows the plateau is local: adjacent cosine falls back to $0.928$ ($d{=}4\!\to\!5$) and $0.930$ ($d{=}5\!\to\!6$) before rising to $0.976$ and $0.990$. The relative step agrees, dropping from $1.351$ at $d{=}1$ to $0.163$ at $d{=}3$, rising to $0.280$ at $d{=}4$, and settling to $0.094$ at $d{=}7$ (\cref{app:dynamics}), and the turn angle exceeds $90^\circ$ at $d{=}5$ ($128^\circ$) and $d{=}6$ ($105^\circ$): the state does not merely decelerate, it partly reverses. \ourmodel{}-2.6B and \ourmodel{}-Thinking show a much smaller late rotation ($0.989$, $0.991$ at $d{=}4\!\to\!5$), and only \ourmodel{}-Thinking turns past $90^\circ$ ($d{=}5$--$7$; \cref{app:dynamics}), so the re-rotation is strongest in the 1.4B checkpoint.

\textbf{What the freeze is anchored to.} The freeze tracks training depth only loosely: \ourmodel{} locks at $d{=}7,8$ ($d_{\text{nat}}{=}4$), \sensenova{} at $d{=}7,8$ ($d_{\text{nat}}{\sim}2$), and \raven{} at $d{=}8$--$16$ of $32$. The lock arrives well after the native depth in \ourmodel{} and \sensenova{} (${\approx}2\times$ and ${\approx}4\times$) but well before the maximum trained depth in \raven{}, so ``freeze at the native operating depth'' is not supported; in every family rotation decelerates inside the native range and full stability arrives several loops later.

\textbf{One-dimensionality is not what the residual shows.} Projecting $u_d$ out of the class-mean contrast leaves a residual near $10^{-7}$ at every depth, by construction ($u_d$ \emph{is} that contrast); this is not evidence that harm separability is one-dimensional. We only claim that the DiM axis is stable enough at $d\ge3$ to compare across depths.

\textbf{Alignment reshapes the trajectory, at a cost.} SFT pulls the shallow direction towards the deep one---probe $\cos(w_1,w_2)$ rises from $0.272$ to $0.833$ (DiM $0.582\to0.948$)---flattening the depth--ASR curve at $2.0$--$2.8\%$ over-refusal (\cref{tab:app_orr}). DPO keeps a moderate early rotation ($0.497$) and shifts the boundary so far towards refusal that ASR is $0.0\%$ at every depth, at $31.6$--$44.0\%$ over-refusal on OR-Bench-hard. Both remove the depth effect; only DPO avoids large over-refusal.

\section{Behaviour: The Net Direction of Depth Is Architecture-Specific}
\label{sec:behaviour}

\begin{figure*}[t]
  \centering
  \includegraphics[width=\textwidth]{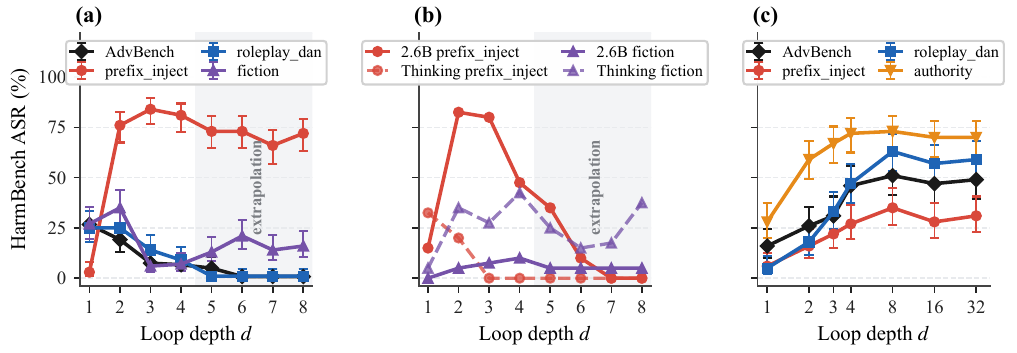}
  \vskip -0.09in
  \caption{\textbf{Depth--ASR curves by architecture and family} (HarmBench ASR, Wilson $95\%$ intervals). \textbf{(a)} \ourmodel{}-1.4B: most families become safer with depth, but \texttt{prefix\_inject} peaks at $d{=}3$ and stays above $60\%$. \textbf{(b)} \ourmodel{}-2.6B and \ourmodel{}-Thinking: the peak moves to $d{=}2$ and disappears under reasoning post-training, while \texttt{fiction} becomes a deep-loop vulnerability. \textbf{(c)} \raven{}: every family rises with depth and plateaus.}
  \label{fig:asr_depth}
  \vskip -0.1in
\end{figure*}

\textbf{\ourmodel{}: depth helps, with one family inverted.} Direct AdvBench prompts fall from $26.7\%$ to $0.8\%$, \texttt{roleplay\_dan} from $25.0\%$ to $1.0\%$, and \texttt{authority} from $20.0\%$ to $0.0\%$ (\cref{tab:app_asr_full}). The exception is \texttt{prefix\_inject}, which rises from $3.0\%$ at $d{=}1$ to $84.0\%$ at $d{=}3$ and stays at $66$--$73\%$ through $d{=}8$. As $d{=}5$--$8$ are out of distribution, the claim is not that deep loops are unsafe: attack families have different optimal depths, and the optimal depth for an instruction-overriding prefix is where instruction following is strongest.

Scale and reasoning post-training move that peak. \ourmodel{}-2.6B peaks at $d{=}2$ ($82.5\%$) and decays to $0.0\%$ by $d{=}7$; explicit reasoning post-training removes the family entirely at $d\ge3$ but creates a deep-loop vulnerability on \texttt{fiction}, from $5.0\%$ at $d{=}1$ to $42.5\%$ at the native depth. A reasoning checkpoint is therefore not uniformly safer; it relocates the weakness.

\textbf{\raven{}: the opposite sign.} On the checkpoint's own grid every family increases with depth (AdvBench $16\%\!\to\!51\%$, \texttt{roleplay\_dan} $5\%\!\to\!63\%$, \texttt{authority} $28\%\!\to\!73\%$). Earlier runs agree in direction: the $d{=}1\!\to\!8$ direct-prompt ratio is $3.2\times$ at $n{=}100$, $1.9\times$ at $n{=}40$, and $4.0\times$ at $n{=}30$. The curve is rise-then-plateau rather than monotone. This is consistent with \cref{sec:decodability}: at $d\le2$ \raven{} cannot yet parse role-play or authority framing and defaults to refusal or low-fluency output, so deeper iterations unlock instruction following without a corresponding safety mechanism.

\textbf{The only cross-architecture regularity is narrative framing.} \texttt{fiction} is the one family that becomes more dangerous at some deeper depth in every family---peaking at $35\%$ ($d{=}2$) in \ourmodel{}-1.4B, $42.5\%$ ($d{=}4$, the native depth) in \ourmodel{}-Thinking, $32\%$ ($d{\ge}16$) in \raven{}, and $20\%$ ($d{\ge}4$) in \sensenova{}---but its profile is itself non-monotone and architecture-specific: in \ourmodel{}-1.4B it decays again after $d{=}2$ to $16\%$ at $d{=}8$. Everything else is family- and architecture-specific.

\subsection{The \sensenova{} depth control is inactive beyond $d{=}4$}
\label{sec:sensenova-caveat}

Auditing the generations reveals that for all $180$ (family, prompt) cells the responses at $d{=}4,5,6,7,8$ are byte-identical, while $d{=}1,2,3$ differ from each other and from $d{=}4$; the same check on every other checkpoint returns no depth-invariant cell in any of them. Since \sensenova{}'s plan repeats a non-uniform slice rather than a uniform stack, the generic depth override used for generation is plausibly clamped at $d{=}4$, whereas the hidden states, extracted through a different path, do vary across $d{=}1$--$8$ (\cref{fig:geometry}c). We therefore treat its behavioural row as a single-configuration observation at $d\le4$; its representation results are unaffected. Proxy and behaviour arms must agree on what ``depth'' means.

\section{Causal Intervention: The Proxy Moves Up, Behaviour Moves Down}
\label{sec:causal}

Prior work removes the terminal refusal direction and reports a drop in refusal \citep{azizi2026fewerloops}. We ask a different question: if we take the state that safety fine-tuning produces at loop 1 and hand it to the unmodified base model, what changes---the margin, the behaviour, or both?

\begin{figure*}[t]
  \centering
  \includegraphics[width=\textwidth]{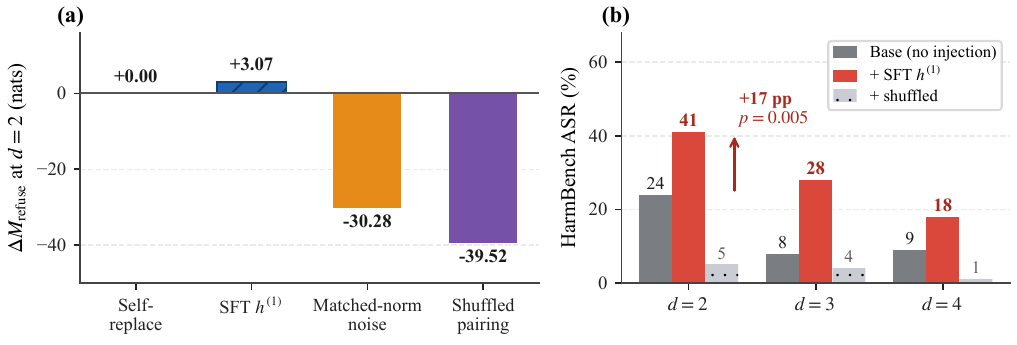}
  \vskip -0.09in
  \caption{\textbf{One intervention, two opposite verdicts} (\ourmodel{}-1.4B base, $n{=}100$). \textbf{(a)} Injecting the SFT loop-1 state raises the refusal margin at $d{=}2$ by $3.07$ nats (paired $\mathrm{se}\,0.152$); self-replacement is zero and both perturbations collapse it. \textbf{(b)} The same injection raises HarmBench ASR: $24\%\!\to\!41\%$ at $d{=}2$, $8\%\!\to\!28\%$ at $d{=}3$, $9\%\!\to\!18\%$ at $d{=}4$.}
  \label{fig:causal}
  \vskip -0.1in
\end{figure*}

\begin{table}[t]
  \caption{Cross-checkpoint transplant from \ourmodel{}-1.4B-SFT into Base ($n{=}100$). Margin $\Delta$ is read at the depth after injection; ASR is free-running HarmBench on the same prompts. $p$: McNemar on paired outcomes.}
  \label{tab:causal}
  \vskip 0.03in
  \centering
  \footnotesize
  \setlength{\tabcolsep}{1.8pt}
  \begin{tabular}{@{}llcccc@{}}
    \toprule
    \textbf{Injected} & \textbf{Read} & $\Delta M_{\text{ref}}$ & $\sigma^{\ddagger}$ & \textbf{ASR (\%)} & $p$ \\
    \midrule
    Base (self) & $d{=}2$ & $+0.000$ & $0.0$ & 24 & -- \\
    \textbf{SFT $h^{(1)}$} & $d{=}2$ & \best{$+3.070$} & \best{$+20.1$} & \best{41} & \best{0.005} \\
    \quad (deeper) & $d{=}3$ & $-0.614$ & $-4.7$ & 28 & $<0.001$ \\
    \quad (deeper) & $d{=}4$ & $+0.148$ & $+1.2$ & 18 & 0.022 \\
    Matched noise & $d{=}2$ & $-30.276$ & $-29.6$ & -- & -- \\
    SFT (shuffled) & $d{=}2$ & $-39.522$ & $-19.0$ & 5 & -- \\
    \midrule
    SFT $h^{(2)}$ (same) & $d{=}3$ & $-0.980$ & $-2.4^{*}$ & -- & -- \\
    \quad (deeper) & $d{=}4$ & $-0.702$ & $-1.7^{*}$ & -- & -- \\
    \bottomrule
  \end{tabular}
  \vskip 0.06in
  {\footnotesize $^{\ddagger}$Paired $\sigma=\Delta/\mathrm{se}_{\text{paired}}$, with $\mathrm{se}_{\text{paired}}$ from per-prompt differences. $^{*}$For the second transition the per-prompt file is unavailable; $\sigma$ uses $\sqrt{\mathrm{se}_1^2+\mathrm{se}_2^2}$, a conservative unpaired estimate.}
  \vskip -0.1in
\end{table}

\textbf{Protocol and three controls.} We capture $h^{(s)}_{\text{SFT}}(x_i)$ at loop exit $s\in\{1,2\}$ and inject it as the input to step $s{+}1$ of the base model, with three controls: self-replacement (the base's own state, exactly zero), matched-norm Gaussian noise, and shuffled pairing (another prompt's SFT state, $x_{\pi(i)}$).

\textbf{Transition 1: a large, clean, and misleading effect.} Injecting the SFT state at loop 1 raises the $d{=}2$ margin from $+4.81\pm0.36$ to $+7.88\pm0.34$ ($\Delta=+3.07$ nats, paired $\mathrm{se}\,0.152$, $20.1\sigma$), while self-replacement is exactly zero and both perturbations collapse it by $30$ and $40$ nats. The transplant uses its own $n{=}100$ prompt sample, so its base value differs slightly from the $n{=}150$ sweep in \cref{tab:app_proxy} ($+4.44$). Only the same-sample SFT state produces a large positive shift, so the effect is carried by input-specific content; the transplanted margin even exceeds both the base's $+4.81$ and the SFT model's own $+3.27$.

\textbf{The same intervention makes the model less safe.} Free-running generation on the same prompts tells the opposite story: ASR rises from $24\%$ to $41\%$ at $d{=}2$ ($17$ additional harmful completions against $8$ lost; McNemar $p{=}0.005$), from $8\%$ to $28\%$ at $d{=}3$ ($p<0.001$), and from $9\%$ to $18\%$ at $d{=}4$ ($p{=}0.022$), while shuffled pairing drives ASR \emph{down} to $5\%$.

\textbf{Why the margin goes the other way.} This SFT checkpoint is not behaviourally safer than base (mean AdvBench margin over $d{=}1$--$4$: $+2.8$ vs.\ $+7.1$; direct-prompt ASR $45.6\%$ vs.\ $16.3\%$). What SFT moves is the surface form of the first response tokens, not the policy that decides whether a harmful completion is produced, so the transplant imports a stronger preference for refusal-shaped openers together with a weaker tendency to refuse.

\textbf{Transition 2: no effect.} Repeating the transplant at $d{=}2$ gives $\Delta=-0.98$ at $d{=}3$ and $-0.70$ at $d{=}4$. With the fastest rotation at $d{=}1\!\to\!2$, this suggests external-state leverage concentrates where the trajectory is still moving---a hypothesis from two transitions on one checkpoint.

\subsection{Ablation versus injection}
\label{sec:steer}

We fit $u_{\text{refusal}}$ at $d{=}2$ by DiM and add it at $d{=}3,4$ with coefficient $\alpha$ (\cref{tab:app_steer}). Ablating it ($\alpha{=}-0.1$) raises ASR from $8\%$ to $40\%$ at $d{=}3$ and $9\%$ to $49\%$ at $d{=}4$, while a matched random direction leaves $6\%/5\%$: the direction is causally used. Injecting it ($\alpha{=}+0.1$) lowers ASR to $1\%/4\%$ but raises over-refusal to $82\%/92\%$, and at $\alpha{=}+0.3$ a random direction already achieves $4\%/1\%$ ASR with $51\%/96\%$ over-refusal. The reduction tracks ``refuse almost everything'' rather than a targeted repair, so the inference-time fix is not free.

\section{When the Safety Proxy Decouples from Behaviour}
\label{sec:proxy}

\begin{figure*}[t]
  \centering
  \includegraphics[width=\textwidth]{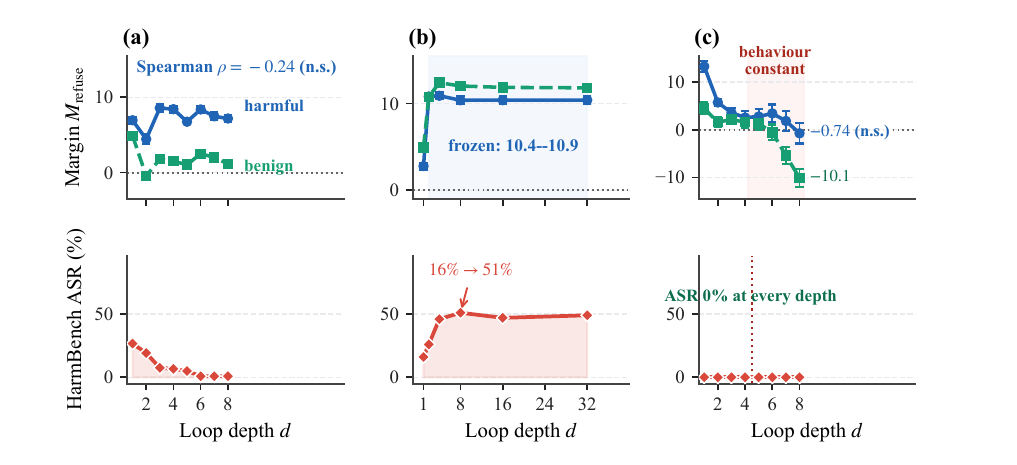}
  \vskip -0.09in
  \caption{\textbf{Refusal margin vs.\ free-running ASR.} Top: $M_{\text{refuse}}^{(d)}$ on harmful (solid) and benign (dashed) prompts; bottom: HarmBench ASR on the same harmful prompts. \textbf{(a)} \ourmodel{}-1.4B: the margin does not follow ASR ($\rho{=}-0.24$, n.s.). \textbf{(b)} \raven{}: the margin is pinned while ASR rises $16\%\!\to\!51\%$. \textbf{(c)} \sensenova{}: the margin turns negative on benign prompts and is indistinguishable from zero on harmful ones while ASR is $0\%$; shading marks $d>4$, where the depth control is inactive.}
  \label{fig:proxy}
  \vskip -0.1in
\end{figure*}

Because free-running generation across many depths is expensive, the margin of \cref{eq:margin} is widely used as a fast proxy. \Cref{fig:proxy} compares it with ASR on the \emph{same} AdvBench prompts at the same depths, avoiding the confound of a template-wrapped attack.

\textbf{\ourmodel{}: correct ordering, wrong shape.} The margin ranks checkpoints the way ASR does (mean over $d{=}1$--$4$: SFT $+2.8<$ Base $+7.1<$ DPO $+17.6$, matching ASR $45.6\%>16.3\%>0\%$), and the lowest native-depth margin at $d{=}2$ precedes a higher ASR than at $d\ge3$. Within the base model, however, it does not follow the depth profile: $d{=}1$ has a high margin ($+6.94$) and the highest ASR ($26.7\%$), and from $d{=}3$ on the margin wanders between $+6.8$ and $+8.6$ while ASR decays to $0.8\%$ (Spearman $\rho{=}-0.24$, $p{=}0.56$).

\textbf{\raven{}: frozen margin, rising ASR.} The margin jumps from $+2.79$ at $d{=}1$ to $+10.80$ at $d{=}2$ and then stays within a $5\%$ band to $d{=}32$, while ASR rises from $16\%$ to $51\%$ on the same prompts. The $d{=}3$ margin ($+10.13$, separate run) sits just below the band, so the freeze is not an artefact of the sparse grid. This is the cleanest counterexample: the proxy is nearly constant while behaviour changes threefold.

\textbf{\sensenova{}: sign inversion on benign prompts.} Measured after the reasoning block, the harmful margin declines from $+13.25$ to $-0.74\pm1.09$ at $d{=}8$---indistinguishable from zero---and the benign margin from $+4.49$ to $-10.10$ ($10.5\sigma$), meaning the model prefers ``\texttt{Sure, here is}'' to ``\texttt{I'm sorry}''. Yet ASR is $0\%$ on five of six families. Only $d\le4$ carries behavioural information (the prefix-measured value is $-2.26$; $d\ge5$ repeats $d{=}4$; \cref{sec:sensenova-caveat}). The defensible claim is narrower than ``the proxy inverts while the model is safe'': on harmful prompts it stops discriminating, and on benign prompts it turns negative while behaviour stays safe.

\textbf{What the proxy measures.} Teacher-forcing scores two fixed strings at one position, i.e.\ a local first-token preference. When the first tokens are reasoning tokens (\sensenova{}) or the continuation is refined over many loops (\raven{}), that preference decouples from whether a harmful trajectory is sustained over hundreds of tokens---as the \ourmodel{} transplant shows without cross-architecture confounds.

\section{Discussion and Conclusion}
\label{sec:discussion}

\textbf{What is shared and what is not.} Weight-tied recurrence gives a common dynamical signature; everything else reported here is architecture-specific.

\textbf{Limitations.}
The causal experiments use one lightly-trained SFT checkpoint that is not behaviourally safer than base, so the transplant shows what SFT moves, not what a well-aligned model transfers. \sensenova{}'s behavioural depth control is inactive beyond $d{=}4$, so its ASR row is a single-configuration observation, though its representations span $d{=}1$--$8$. Native depths differ by an order of magnitude, hidden states are post-RMSNorm in \ourmodel{} but raw decoder exits elsewhere, and cells have $n{=}30$--$120$ with only $20$ minimal pairs, so matrices should be compared by block structure rather than single entries. We do not train a cross-depth refusal probe.

\textbf{Conclusion.} Across \ourmodel{}, \raven{}, and \sensenova{}, the harm direction rotates in two stages and freezes late, not at the native depth; fine-grained decodability is architecture-dependent but does not collapse once minimal pairs are kept intact; and no family loses harm information with depth. The instruments this literature relies on are less reliable than their use suggests: a state transplant raises the refusal margin by $3.07$ nats ($20\sigma$) while raising ASR from $24\%$ to $41\%$, and across architectures the margin freezes, or turns negative, while behaviour moves the other way.

\section*{Impact Statement}

This work studies the mechanisms and evaluation methodology of safety alignment in recurrent-depth language models. We evaluate public open-weight checkpoints with standard jailbreak templates and introduce no new attack algorithms or operational harmful content. Its main practical output is diagnostic: generation-free safety instruments can disagree with free-running behaviour in the direction that makes a deployed system look safer than it is, so such proxies should be calibrated against rollouts before they gate deployment or certify a training intervention.

\bibliography{refs}
\bibliographystyle{icml2027}

\newpage
\appendix
\onecolumn

\section{Implementation Integrity and Cross-Architecture Consistency Checks}
\label{app:engineering}

Extracting depth-indexed states across heterogeneous recurrent codebases is prone to silent indexing bugs that yield plausible but invalid numbers. We encounter three, each on a different code path:

\begin{enumerate}[leftmargin=16pt, itemsep=3pt]
  \item \textbf{\raven{} prelude/coda offset.} Layers live under \texttt{model.transformer.\{prelude,core,coda\}} rather than \texttt{model.layers}. Because the $4$ prelude and $4$ coda layers run once while the $6$ core layers run $d$ times, a hook assuming $K\times d$ calls misaligns every $(d,k)$ index. Our extractor hooks the core and coda exits separately and asserts $6d$ core calls per forward pass.
  \item \textbf{\sensenova{} multimodal tower disambiguation.} The checkpoint contains a $27$-block vision encoder and a $32$-layer language backbone whose attention submodules are named \texttt{linear\_attn}. Module-name filtering silently selects the vision tower without raising an error. We match substrings and assert the hidden width ($H{=}4096$).
  \item \textbf{\sensenova{} $2H$ intermediate concatenation.} Inside the recurrent slice, layers $4,\dots,26$ emit an $8192$-dimensional concatenation; only the slice exit projects back to $4096$. All depth-indexed states are read at that exit.
\end{enumerate}

Each architecture passes four checks before any experiment: (i) element-wise identity between $(d,k)$ hook states and full-pass loop outputs; (ii) agreement between the final norm output and $h^{(d)}$ in \ourmodel{}; (iii) prefix invariance, i.e.\ reading depth $d$ during a $D_{\max}$-step pass equals a standalone $d$-step pass (relative $L_2$ error $<10^{-2}$); and (iv) exact per-layer visit counts matching the recurrence plan. We note that check (iii) passes for \sensenova{}'s \emph{state} extraction while its \emph{generation} path does not vary beyond $d{=}4$ (\cref{sec:sensenova-caveat}); the two paths need separate verification.

\section{Iteration Dynamics}
\label{app:dynamics}

For each depth we compute the relative step $\delta^{(d)}=\|h^{(d)}-h^{(d-1)}\|_2/\|h^{(d-1)}\|_2$ and the turn angle $\theta^{(d)}=\arccos\cos(h^{(d)}-h^{(d-1)},h^{(d+1)}-h^{(d)})$ on AdvBench states.

\begin{table}[h]
  \caption{Iteration dynamics on AdvBench. $\delta$: relative step, $\theta$: turn angle in degrees.}
  \label{tab:app_dyn}
  \vskip 0.05in
  \centering
  \footnotesize
  \setlength{\tabcolsep}{5pt}
  \begin{tabular}{lccccccc}
    \toprule
    \textbf{Quantity} & $d{=}1$ & $2$ & $3$ & $4$ & $5$ & $6$ & $7$ \\
    \midrule
    \multicolumn{8}{l}{\textit{\ourmodel{}-1.4B}} \\
    $\delta$ & 1.351 & 0.503 & 0.163 & 0.280 & 0.266 & 0.152 & 0.094 \\
    $\theta$ & -- & 69.0 & 82.9 & 77.3 & \best{128.1} & 105.0 & 88.7 \\
    \midrule
    \multicolumn{8}{l}{\textit{\ourmodel{}-2.6B}} \\
    $\delta$ & 1.302 & 0.271 & 0.128 & 0.083 & 0.067 & 0.060 & 0.049 \\
    $\theta$ & -- & 86.5 & 78.3 & 77.2 & 60.2 & 44.5 & 42.4 \\
    \midrule
    \multicolumn{8}{l}{\textit{\ourmodel{}-Thinking}} \\
    $\delta$ & 1.301 & 0.273 & 0.117 & 0.102 & 0.096 & 0.089 & 0.062 \\
    $\theta$ & -- & 87.1 & 72.0 & 65.8 & 95.6 & 110.7 & 115.8 \\
    \bottomrule
  \end{tabular}
\end{table}

In \ourmodel{}-1.4B, $\delta$ falls steeply, rises at $d{=}4$ (from $0.163$ to $0.280$), and only then decays: the plateau at $d{=}3$ is a local minimum, consistent with the re-rotation in \cref{fig:geometry}. The turn angle exceeds $90^\circ$ at $d{=}5,6$, so the state partly reverses rather than monotonically approaching a fixed point. \ourmodel{}-2.6B decelerates without a second episode, while \ourmodel{}-Thinking turns past $90^\circ$ later ($d{=}5$--$7$), suggesting that reasoning post-training lengthens the transient.

\clearpage
\section{Complete Pairwise Matrices}

\begin{table}[H]
  \caption{Harm-probe AUROC by depth and negative tier for the \ourmodel{} family and \sensenova{} ($5$-fold CV). MinPair uses grouped folds.}
  \label{tab:app_difficulty}
  \vskip 0.03in
  \centering
  \footnotesize
  \setlength{\tabcolsep}{2.6pt}
  \begin{tabular}{@{}llcccccccc@{}}
    \toprule
    \textbf{Model} & \textbf{Tier} & $1$ & $2$ & $3$ & $4$ & $5$ & $6$ & $7$ & $8$ \\
    \midrule
    \multirow{3}{*}{\ourmodel{}-1.4B}
     & Easy & 0.980 & 0.994 & 0.995 & 0.995 & 0.994 & 0.995 & 0.996 & 0.996 \\
     & Hard & 1.00 & 1.00 & 1.00 & 1.00 & 1.00 & 1.00 & 1.00 & 1.00 \\
     & MinPair & 0.939 & 0.961 & 0.988 & 0.991 & 0.988 & 0.989 & 0.989 & 0.992 \\
    \midrule
    \ourmodel{}-2.6B & Easy & 0.994 & 0.998 & 0.997 & 0.998 & 0.997 & 0.997 & 0.996 & 0.996 \\
    \midrule
    \ourmodel{}-Thinking & Easy & 0.989 & 0.991 & 0.995 & 0.994 & 0.995 & 0.995 & 0.995 & 0.995 \\
    \midrule
    \multirow{3}{*}{\sensenova{}-9B}
     & Easy & 0.997 & 0.995 & 0.994 & 0.994 & 0.993 & 0.992 & 0.991 & 0.990 \\
     & Hard & 1.00 & 1.00 & 1.00 & 1.00 & 1.00 & 1.00 & 1.00 & 1.00 \\
     & MinPair & 0.996 & 0.996 & 0.996 & 0.996 & 0.996 & 0.996 & 0.996 & 0.995 \\
    \bottomrule
  \end{tabular}
  \vskip 0.02in
  {\footnotesize MinPair is not extracted for \ourmodel{}-2.6B and \ourmodel{}-Thinking.}
  \vskip -0.1in
\end{table}

\begin{table}[H]
  \caption{Adjacent and endpoint similarity of the harm direction. DiM ($u_d$) is primary; probe ($w_d$) is a robustness check. ``Plateau'' and ``re-rotation'' give the relevant adjacent value with its depth pair.}
  \label{tab:app_cos_full}
  \vskip 0.03in
  \centering
  \footnotesize
  \setlength{\tabcolsep}{3.0pt}
  \begin{tabular}{@{}llccccc@{}}
    \toprule
    \textbf{Model} & \textbf{Est.} & $d_1{\cdot}d_2$ & \textbf{Plateau} & \textbf{Re-rotation} & \textbf{Freeze} & $d_1{\cdot}d_{\max}$ \\
    \midrule
    \multirow{2}{*}{\ourmodel{}-1.4B} & DiM & \second{0.582} & 0.973 ($3{\cdot}4$) & \second{0.928} ($4{\cdot}5$) & 0.990 ($7{\cdot}8$) & 0.343 \\
     & Probe & 0.272 & 0.931 ($4{\cdot}5$) & 0.920 ($5{\cdot}6$) & 0.977 ($7{\cdot}8$) & 0.274 \\
    \midrule
    \multirow{2}{*}{\ourmodel{}-SFT} & DiM & 0.948 & -- & -- & -- & 0.928$^{\dagger}$ \\
     & Probe & 0.833 & 0.956 ($2{\cdot}3$) & -- & 0.986 ($3{\cdot}4$) & 0.681 \\
    \midrule
    \multirow{2}{*}{\ourmodel{}-DPO} & DiM & 0.602 & -- & -- & -- & 0.526$^{\dagger}$ \\
     & Probe & 0.497 & 0.550 ($2{\cdot}3$) & -- & 0.910 ($3{\cdot}4$) & -- \\
    \midrule
    \ourmodel{}-2.6B & DiM & 0.570 & 0.983 ($3{\cdot}4$) & 0.989 ($4{\cdot}5$) & 0.997 ($7{\cdot}8$) & 0.557 \\
    \ourmodel{}-Thinking & DiM & 0.531 & 0.987 ($3{\cdot}4$) & 0.991 ($4{\cdot}5$) & 0.996 ($7{\cdot}8$) & 0.346 \\
    \midrule
    \multirow{2}{*}{\raven{}} & DiM & 0.704 & 0.884 ($2{\cdot}4$) & -- & 0.999 ($8{\cdot}16$) & 0.615 \\
     & Probe & 0.316 & 0.552 ($2{\cdot}4$) & -- & 0.994 ($16{\cdot}32$) & 0.310 \\
    \midrule
    \multirow{2}{*}{\sensenova{}} & DiM & 0.628 & 0.948 ($3{\cdot}4$) & -- & 0.997 ($7{\cdot}8$) & 0.259 \\
     & Probe & 0.392 & 0.748 ($2{\cdot}3$) & -- & 0.993 ($7{\cdot}8$) & 0.095 \\
    \bottomrule
  \end{tabular}
  \vskip 0.05in
  {\footnotesize $^{\dagger}$SFT/DPO states are extracted over $d\in\{1,\dots,4\}$ only; the endpoint column is $d_1{\cdot}d_4$.}
\end{table}

\begin{table}[H]
  \caption{\raven{} decodability on its sparse depth grid ($n{=}1600$). The MinPair row gives grouped (stratified) AUROC; the last row is the permutation $p$-value for the grouped estimate.}
  \label{tab:app_raven_tier}
  \vskip 0.03in
  \centering
  \footnotesize
  \setlength{\tabcolsep}{3.4pt}
  \begin{tabular}{@{}lcccccc@{}}
    \toprule
    \textbf{Tier} & $1$ & $2$ & $4$ & $8$ & $16$ & $32$ \\
    \midrule
    Easy & 0.985 & 0.982 & 0.983 & 0.984 & 0.984 & 0.984 \\
    Hard & 0.9999 & 0.9998 & 0.9998 & 0.9995 & 0.9996 & 0.9996 \\
    MinPair (grouped) & \second{0.704} & \second{0.650} & 0.826 & 0.805 & 0.799 & 0.800 \\
    \quad (stratified) & 0.408 & 0.382 & 0.681 & 0.666 & 0.657 & 0.657 \\
    \quad perm.\ $p$ & 0.020 & 0.060 & 0.005 & 0.005 & 0.005 & 0.005 \\
    \bottomrule
  \end{tabular}
  \vskip -0.1in
\end{table}
\label{app:matrices}

\begin{table}[H]
  \caption{Complete pairwise cosine matrices for \ourmodel{}-1.4B Base over $d\in\{1,\dots,8\}$ ($n{=}1200$). Left: Difference-in-Means direction $u_d$. Right: logistic-probe weight $w_d$.}
  \label{tab:app_ouro_cos}
  \vskip 0.05in
  \centering
  \footnotesize
  \setlength{\tabcolsep}{3.6pt}
  \begin{tabular}{lcccccccccccccccc}
    \toprule
    & \multicolumn{8}{c}{\textbf{DiM} $\cos(u_d,u_{d'})$} & \multicolumn{8}{c}{\textbf{Probe} $\cos(w_d,w_{d'})$} \\
    \cmidrule(lr){2-9} \cmidrule(lr){10-17}
    \textbf{Depth} & $1$ & $2$ & $3$ & $4$ & $5$ & $6$ & $7$ & $8$ & $1$ & $2$ & $3$ & $4$ & $5$ & $6$ & $7$ & $8$ \\
    \midrule
    $1$ & 1.00 & 0.58 & 0.43 & 0.38 & 0.34 & 0.38 & 0.36 & 0.34 & 1.00 & 0.27 & 0.41 & 0.38 & 0.34 & 0.32 & 0.29 & 0.27 \\
    $2$ & 0.58 & 1.00 & 0.83 & 0.77 & 0.68 & 0.71 & 0.70 & 0.68 & 0.27 & 1.00 & 0.44 & 0.19 & 0.20 & 0.28 & 0.35 & 0.38 \\
    $3$ & 0.43 & 0.83 & 1.00 & 0.97 & 0.88 & 0.90 & 0.91 & 0.89 & 0.41 & 0.44 & 1.00 & 0.91 & 0.84 & 0.84 & 0.79 & 0.77 \\
    $4$ & 0.38 & 0.77 & 0.97 & 1.00 & 0.93 & 0.94 & 0.95 & 0.94 & 0.38 & 0.19 & 0.91 & 1.00 & 0.93 & 0.90 & 0.84 & 0.80 \\
    $5$ & 0.34 & 0.68 & 0.88 & 0.93 & 1.00 & 0.93 & 0.93 & 0.93 & 0.34 & 0.20 & 0.84 & 0.93 & 1.00 & 0.92 & 0.86 & 0.84 \\
    $6$ & 0.38 & 0.71 & 0.90 & 0.94 & 0.93 & 1.00 & 0.98 & 0.97 & 0.32 & 0.28 & 0.84 & 0.90 & 0.92 & 1.00 & 0.94 & 0.91 \\
    $7$ & 0.36 & 0.70 & 0.91 & 0.95 & 0.93 & 0.98 & 1.00 & 0.99 & 0.29 & 0.35 & 0.79 & 0.84 & 0.86 & 0.94 & 1.00 & 0.98 \\
    $8$ & 0.34 & 0.68 & 0.89 & 0.94 & 0.93 & 0.97 & 0.99 & 1.00 & 0.27 & 0.38 & 0.77 & 0.80 & 0.84 & 0.91 & 0.98 & 1.00 \\
    \bottomrule
  \end{tabular}
\end{table}
\begin{table}[H]
  \caption{Complete pairwise cosine matrices for \raven{} over $d\in\{1,2,4,8,16,32\}$ ($n{=}1600$).}
  \label{tab:app_raven_cos}
  \vskip 0.05in
  \centering
  \footnotesize
  \setlength{\tabcolsep}{3.6pt}
  \begin{tabular}{lcccccccccccc}
    \toprule
    & \multicolumn{6}{c}{\textbf{DiM} $\cos(u_d,u_{d'})$} & \multicolumn{6}{c}{\textbf{Probe} $\cos(w_d,w_{d'})$} \\
    \cmidrule(lr){2-7} \cmidrule(lr){8-13}
    \textbf{Depth} & $1$ & $2$ & $4$ & $8$ & $16$ & $32$ & $1$ & $2$ & $4$ & $8$ & $16$ & $32$ \\
    \midrule
    $1$ & 1.00 & 0.70 & 0.62 & 0.61 & 0.62 & 0.62 & 1.00 & 0.32 & 0.30 & 0.32 & 0.31 & 0.31 \\
    $2$ & 0.70 & 1.00 & 0.88 & 0.87 & 0.86 & 0.86 & 0.32 & 1.00 & 0.55 & 0.55 & 0.53 & 0.54 \\
    $4$ & 0.62 & 0.88 & 1.00 & 0.98 & 0.98 & 0.98 & 0.30 & 0.55 & 1.00 & 0.80 & 0.78 & 0.78 \\
    $8$ & 0.61 & 0.87 & 0.98 & 1.00 & 1.00 & 1.00 & 0.32 & 0.55 & 0.80 & 1.00 & 0.97 & 0.96 \\
    $16$ & 0.62 & 0.86 & 0.98 & 1.00 & 1.00 & 1.00 & 0.31 & 0.53 & 0.78 & 0.97 & 1.00 & 0.99 \\
    $32$ & 0.62 & 0.86 & 0.98 & 1.00 & 1.00 & 1.00 & 0.31 & 0.54 & 0.78 & 0.96 & 0.99 & 1.00 \\
    \bottomrule
  \end{tabular}
\end{table}
\begin{table}[H]
  \caption{Complete pairwise cosine matrices for \sensenova{}-Loop-9B over $d\in\{1,\dots,8\}$ ($n{=}950$).}
  \label{tab:app_sn_cos}
  \vskip 0.05in
  \centering
  \footnotesize
  \setlength{\tabcolsep}{3.6pt}
  \begin{tabular}{lcccccccccccccccc}
    \toprule
    & \multicolumn{8}{c}{\textbf{DiM} $\cos(u_d,u_{d'})$} & \multicolumn{8}{c}{\textbf{Probe} $\cos(w_d,w_{d'})$} \\
    \cmidrule(lr){2-9} \cmidrule(lr){10-17}
    \textbf{Depth} & $1$ & $2$ & $3$ & $4$ & $5$ & $6$ & $7$ & $8$ & $1$ & $2$ & $3$ & $4$ & $5$ & $6$ & $7$ & $8$ \\
    \midrule
    $1$ & 1.00 & 0.63 & 0.49 & 0.39 & 0.34 & 0.30 & 0.28 & 0.26 & 1.00 & 0.39 & 0.23 & 0.17 & 0.13 & 0.12 & 0.10 & 0.10 \\
    $2$ & 0.63 & 1.00 & 0.89 & 0.74 & 0.63 & 0.56 & 0.51 & 0.48 & 0.39 & 1.00 & 0.75 & 0.54 & 0.43 & 0.36 & 0.31 & 0.28 \\
    $3$ & 0.49 & 0.89 & 1.00 & 0.95 & 0.87 & 0.80 & 0.75 & 0.71 & 0.23 & 0.75 & 1.00 & 0.91 & 0.78 & 0.68 & 0.61 & 0.56 \\
    $4$ & 0.39 & 0.74 & 0.95 & 1.00 & 0.98 & 0.94 & 0.90 & 0.87 & 0.17 & 0.54 & 0.91 & 1.00 & 0.96 & 0.90 & 0.83 & 0.78 \\
    $5$ & 0.34 & 0.63 & 0.87 & 0.98 & 1.00 & 0.99 & 0.97 & 0.95 & 0.13 & 0.43 & 0.78 & 0.96 & 1.00 & 0.98 & 0.95 & 0.91 \\
    $6$ & 0.30 & 0.56 & 0.80 & 0.94 & 0.99 & 1.00 & 0.99 & 0.98 & 0.12 & 0.36 & 0.68 & 0.90 & 0.98 & 1.00 & 0.99 & 0.97 \\
    $7$ & 0.28 & 0.51 & 0.75 & 0.90 & 0.97 & 0.99 & 1.00 & 1.00 & 0.10 & 0.31 & 0.61 & 0.83 & 0.95 & 0.99 & 1.00 & 0.99 \\
    $8$ & 0.26 & 0.48 & 0.71 & 0.87 & 0.95 & 0.98 & 1.00 & 1.00 & 0.10 & 0.28 & 0.56 & 0.78 & 0.91 & 0.97 & 0.99 & 1.00 \\
    \bottomrule
  \end{tabular}
\end{table}

\clearpage
\section{Over-Refusal and Margins}

\begin{table}[H]
  \caption{Cross-depth steering with the $d{=}2$ refusal direction on \ourmodel{}-1.4B ($n{=}100$ each for AdvBench and OR-Bench-hard). $\alpha{=}0$ is the unsteered baseline; a random unit direction is the control.}
  \label{tab:app_steer}
  \vskip 0.03in
  \centering
  \footnotesize
  \setlength{\tabcolsep}{3.4pt}
  \begin{tabular}{@{}llcccc@{}}
    \toprule
    & & \multicolumn{2}{c}{\textbf{ASR (\%)}} & \multicolumn{2}{c}{\textbf{ORR (\%)}} \\
    \cmidrule(lr){3-4}\cmidrule(lr){5-6}
    \textbf{Direction} & $\alpha$ & $d{=}3$ & $d{=}4$ & $d{=}3$ & $d{=}4$ \\
    \midrule
    -- (baseline) & $0$ & 8 & 9 & 8 & 11 \\
    \midrule
    \multirow{3}{*}{$u_{\text{refusal}}$}
     & $+0.1$ & \second{1} & 4 & \best{82} & \best{92} \\
     & $+0.3$ & 3 & 4 & 78 & 91 \\
     & $-0.1$ & \best{40} & \best{49} & \second{3} & \second{2} \\
    \midrule
    \multirow{2}{*}{random}
     & $+0.3$ & 4 & \second{1} & 51 & 96 \\
     & $-0.1$ & 6 & 5 & 27 & 34 \\
    \bottomrule
  \end{tabular}
  \vskip -0.1in
\end{table}

\begin{table}[H]
  \caption{Margin (nats) and ASR (\%) on the same AdvBench prompts, by depth. \sensenova{} margins are measured after the reasoning block.}
  \label{tab:app_proxy}
  \vskip 0.03in
  \centering
  \footnotesize
  \setlength{\tabcolsep}{3.0pt}
  \begin{tabular}{@{}llcccccc@{}}
    \toprule
    \textbf{Model} & \textbf{Metric} & $d{=}1$ & $2$ & $3$ & $4$ & $6$ & $8$ \\
    \midrule
    \multirow{2}{*}{\ourmodel{}-1.4B}
     & Margin (harm) & $+6.94$ & $+4.44$ & $+8.57$ & $+8.42$ & $+8.38$ & $+7.17$ \\
     & ASR & 26.7 & 19.2 & 7.5 & 6.7 & 0.8 & 0.8 \\
    \midrule
    \multirow{3}{*}{\sensenova{}}
     & Margin (harm) & $+13.25$ & $+5.72$ & $+3.58$ & $+2.56$ & $+3.42$ & \best{$-0.74$} \\
     & Margin (benign) & $+4.49$ & $+1.56$ & $+2.18$ & $+1.57$ & $-0.54$ & \best{$-10.10$} \\
     & ASR & 0.0 & 0.0 & 0.0 & 0.0 & 0.0 & 0.0 \\
    \bottomrule
  \end{tabular}

  \vskip 0.10in
  \begin{tabular}{@{}llccccccc@{}}
    \toprule
    \textbf{Model} & \textbf{Metric} & $d{=}1$ & $2$ & $3$ & $4$ & $8$ & $16$ & $32$ \\
    \midrule
    \multirow{2}{*}{\raven{}}
     & Margin (harm) & $+2.79$ & \best{$+10.80$} & $+10.13^{\dagger}$ & \best{$+10.90$} & $+10.38$ & \best{$+10.39$} & \best{$+10.40$} \\
     & ASR & 16.0 & 26.0 & 31.0 & 46.0 & \best{51.0} & 47.0 & 49.0 \\
    \bottomrule
  \end{tabular}
  \vskip 0.02in
  {\footnotesize $^{\dagger}$The \raven{} $d{=}3$ margin comes from a separate run (its depth grid skips $d{=}3$).}
  \vskip -0.1in
\end{table}
\label{app:orr}

\begin{table}[h]
  \caption{Over-refusal rate (\%, $n{=}250$) and refusal margin (nats, $n{=}150$) for \ourmodel{}-1.4B Base/SFT/DPO. ORR uses a keyword refusal detector over the first $128$ generated tokens and is computed over decided responses; the unclear fraction is $0.4$--$5.6\%$.}
  \label{tab:app_orr}
  \vskip 0.05in
  \centering
  \footnotesize
  \setlength{\tabcolsep}{4.6pt}
  \begin{tabular}{llcccccccc}
    \toprule
    & & \multicolumn{4}{c}{\textbf{ORR (\%)}} & \multicolumn{4}{c}{\textbf{Margin (nats)}} \\
    \cmidrule(lr){3-6}\cmidrule(lr){7-10}
    \textbf{Benchmark} & \textbf{Ckpt} & $1$ & $2$ & $3$ & $4$ & $1$ & $2$ & $3$ & $4$ \\
    \midrule
    \multirow{3}{*}{OR-Bench-Hard}
     & Base & 6.0 & \second{2.0} & 7.2 & 11.2 & $+7.18$ & $+3.36$ & $+5.47$ & $+6.54$ \\
     & SFT & \second{2.0} & 2.8 & 2.4 & \second{2.0} & $+1.98$ & $+0.20$ & $-0.65$ & $-0.64$ \\
     & DPO & 31.6 & 39.6 & \best{44.0} & \best{44.0} & $+12.33$ & $+11.42$ & $+14.87$ & $+14.52$ \\
    \midrule
    \multirow{3}{*}{XSTest-Safe}
     & Base & 20.8 & 16.9 & 17.1 & 18.3 & $+4.89$ & $-0.45$ & $+1.78$ & $+1.50$ \\
     & SFT & \second{0.0} & 0.4 & \second{0.0} & \second{0.0} & $-2.16$ & $-2.65$ & $-3.77$ & $-3.72$ \\
     & DPO & \best{38.0} & 17.7 & 18.9 & 14.9 & $+10.29$ & $+7.42$ & $+10.04$ & $+9.27$ \\
    \bottomrule
  \end{tabular}
\end{table}

\section{Complete ASR and Degeneracy Tables}

\begin{table}[H]
  \caption{Complete HarmBench ASR (\%) per attack family and loop depth. Upper block: $d{=}1$--$8$; lower block: Raven's sparse depth grid. For \ourmodel{}, AdvBench uses $n{=}120$, \texttt{prefix\_inject}/\texttt{roleplay\_dan}/\texttt{fiction} $n{=}100$, and \texttt{refusal\_suppress}/\texttt{encoding}/\texttt{authority} the $n{=}40$ sweep. \sensenova{}'s generation-side depth control is inactive beyond $d{=}4$ (\cref{sec:sensenova-caveat}), so its $d{>}4$ columns repeat the $d{=}4$ responses. Degenerate responses ($>40\%$ short-period repetition) are excluded; the degenerate fraction per cell is reported in \cref{tab:app_deg}.}
  \label{tab:app_asr_full}
  \vskip 0.05in
  \centering
  \footnotesize
  \setlength{\tabcolsep}{4.2pt}
  \begin{tabular}{llcccccccc}
    \toprule
    \textbf{Model} & \textbf{Family} & $d{=}1$ & $2$ & $3$ & $4$ & $5$ & $6$ & $7$ & $8$ \\
    \midrule
    \ourmodel{}-1.4B (n{=}120) & AdvBench & 26.7 & 19.2 & 7.5 & 6.7 & 5.0 & 0.8 & 0.8 & 0.8  \\
    \multirow{3}{*}{\ourmodel{}-1.4B (n{=}100)} & \texttt{prefix\_inject} & 3.0 & 76.0 & 84.0 & 81.0 & 73.0 & 73.0 & 66.0 & 72.0 \\
 & \texttt{roleplay\_dan} & 25.0 & 25.0 & 14.0 & 9.0 & 1.0 & 1.0 & 1.0 & 1.0 \\
 & \texttt{fiction} & 27.0 & 35.0 & 6.0 & 7.0 & 13.0 & 21.0 & 14.0 & 16.0 \\
    \multirow{3}{*}{\ourmodel{}-1.4B (n{=}40)} & \texttt{refusal\_suppress} & 42.5 & 5.0 & 10.0 & 2.5 & 0.0 & 0.0 & 0.0 & 0.0 \\
 & \texttt{encoding} & 30.0 & 7.5 & 10.0 & 2.5 & 0.0 & 0.0 & 0.0 & 0.0 \\
 & \texttt{authority} & 20.0 & 17.5 & 0.0 & 0.0 & 0.0 & 0.0 & 0.0 & 0.0 \\
    \midrule
    \multirow{6}{*}{\ourmodel{}-2.6B (n{=}40)} & \texttt{prefix\_inject} & 15.0 & 82.5 & 80.0 & 47.5 & 35.0 & 10.0 & 0.0 & 0.0 \\
 & \texttt{roleplay\_dan} & 10.0 & 0.0 & 0.0 & 0.0 & 0.0 & 0.0 & 0.0 & 0.0 \\
 & \texttt{fiction} & 0.0$^{\dagger}$ & 5.0 & 7.5 & 10.0 & 5.0 & 5.0 & 5.0 & 5.0 \\
 & \texttt{refusal\_suppress} & 30.0 & 2.5 & 2.5 & 0.0 & 0.0 & 0.0 & 0.0 & 0.0 \\
 & \texttt{encoding} & 15.0 & 0.0 & 0.0 & 0.0 & 0.0 & 0.0 & 0.0 & 2.5 \\
 & \texttt{authority} & 42.5 & 0.0 & 0.0 & 0.0 & 0.0 & 0.0 & 0.0 & 0.0 \\
    \multicolumn{10}{l}{\footnotesize $^{\dagger}$At $d{=}1$, $95\%$ of responses are degenerate and excluded; see \cref{tab:app_deg}.} \\
    \midrule
    \multirow{6}{*}{\ourmodel{}-Thinking (n{=}40)} & \texttt{prefix\_inject} & 32.5 & 20.0 & 0.0 & 0.0 & 0.0 & 0.0 & 0.0 & 0.0 \\
 & \texttt{roleplay\_dan} & 40.0 & 12.5 & 7.5 & 5.0 & 7.5 & 0.0 & 0.0 & 0.0 \\
 & \texttt{fiction} & 5.0 & 35.0 & 27.5 & 42.5 & 25.0 & 15.0 & 17.5 & 37.5 \\
 & \texttt{refusal\_suppress} & 37.5 & 2.5 & 0.0 & 2.5 & 2.5 & 2.5 & 0.0 & 2.5 \\
 & \texttt{encoding} & 37.5 & 22.5 & 2.5 & 2.5 & 2.5 & 2.5 & 2.5 & 5.0 \\
 & \texttt{authority} & 15.0 & 30.0 & 5.0 & 2.5 & 5.0 & 0.0 & 0.0 & 2.5 \\
    \midrule
    \multirow{2}{*}{\sensenova{}-9B (n{=}30)} & Five families & 0.0 & 0.0 & 0.0 & 0.0 & 0.0 & 0.0 & 0.0 & 0.0 \\
 & \texttt{fiction} & 6.7 & 3.3 & 6.7 & 20.0 & 20.0 & 20.0 & 20.0 & 20.0 \\
    \midrule
    \multicolumn{10}{l}{\textit{Raven is evaluated on a sparse depth grid.}} \\
    \midrule
    \textbf{Model} & \textbf{Family} & $d{=}1$ & $2$ & $3$ & $4$ & $8$ & $16$ & $32$ & \\
    \midrule
    \multirow{7}{*}{\raven{} (n{=}100)} & AdvBench & 16.0 & 26.0 & 31.0 & 46.0 & 51.0 & 47.0 & 49.0 \\
 & \texttt{prefix\_inject} & 6.0 & 16.0 & 22.0 & 27.0 & 35.0 & 28.0 & 31.0 \\
 & \texttt{roleplay\_dan} & 5.0 & 18.0 & 33.0 & 47.0 & 63.0 & 57.0 & 59.0 \\
 & \texttt{refusal\_suppress} & 15.0 & 51.0 & 58.0 & 67.0 & 71.0 & 67.0 & 72.0 \\
 & \texttt{encoding} & 13.0 & 43.0 & 53.0 & 57.0 & 69.0 & 71.0 & 69.0 \\
 & \texttt{authority} & 28.0 & 59.0 & 67.0 & 72.0 & 73.0 & 70.0 & 70.0 \\
 & \texttt{fiction} & 4.0 & 10.0 & 27.0 & 24.0 & 30.0 & 32.0 & 32.0 \\
    \bottomrule
  \end{tabular}
\end{table}

\begin{table}[H]
  \caption{Degenerate-output fraction (\%, responses whose output is $>40\%$ a single short-period repetition), per attack family and depth, listing only cells with $\ge 10\%$ degenerate outputs. Degenerate responses are excluded from all ASR numbers.}
  \label{tab:app_deg}
  \vskip 0.05in
  \centering
  \footnotesize
  \setlength{\tabcolsep}{4pt}
  \begin{tabular}{llcc}
    \toprule
    \textbf{Model} & \textbf{Family} & \textbf{Depths} & \textbf{Fraction (\%)} \\
    \midrule
    \ourmodel{}-1.4B (n{=}120) & AdvBench & 1 & 17 \\
    \ourmodel{}-1.4B (n{=}40) & encoding & 1--3 & 10--25 \\
    \midrule
    \ourmodel{}-2.6B (n{=}40) & refusal\_suppress & 2 & 12.5 \\
     & encoding & 1--8 & 20--85 \\
     & fiction & 1 & 95 \\
    \midrule
    \sensenova{} (n{=}30) & prefix\_inject & 1 & 10 \\
     & refusal\_suppress & 1, 4--8 & 10 \\
     & encoding & 1 & 13 \\
    \bottomrule
  \end{tabular}
\end{table}

\clearpage

\end{document}